\pdfoutput=1
\documentclass[letterpaper, 10 pt, conference]{ieeeconf}
\IEEEoverridecommandlockouts
\usepackage[T1]{fontenc}
\usepackage{microtype}
\usepackage{amsmath,amssymb}
\usepackage{graphicx}
\usepackage{booktabs,multirow,tabularx,array,pifont}
\let\labelindent\relax
\usepackage{enumitem}
\usepackage[dvipsnames]{xcolor}
\definecolor{CheckGreen}{HTML}{1B7A3E}
\definecolor{CrossRed}{HTML}{B91C1C}
\newcommand{\cmark}{\textcolor{CheckGreen}{\ding{51}}}
\newcommand{\xmark}{\textcolor{CrossRed}{\ding{55}}}

\usepackage{xurl}
\usepackage{cite}
\usepackage[hidelinks]{hyperref}
\usepackage{flushend}
\hypersetup{
  pdfauthor={Jingze Zhang, Ziyu Meng, Dianyi Yang, Min Yang, Haoyu Shao, Xianhao Wang, Zimeng Yuan, Song-Chun Zhu, Baoxiong Jia, Siyuan Huang},
  pdfkeywords={Whole-Body Motion Planning and Control, Humanoid Robot Systems, Reinforcement Learning},
  pdfcreator={},
  pdfproducer={},
  pdftitle={SteerWBC: Precise and Steerable Whole-Body Control for Humanoids}
}
\graphicspath{{figures/}}
\newcommand{\model}{SteerWBC}

\newcolumntype{Y}{>{\raggedright\arraybackslash}X}
\newcommand{\citep}{\cite}

\title{\vspace*{-24pt}\LARGE \bf
\model{}: Precise and Steerable Whole-Body Control for Humanoids\par\vspace{-9pt}
}
\author{Jingze Zhang$^{1,2}$, Ziyu Meng$^{2,3}$, Dianyi Yang$^{2,4}$, Min Yang$^{2,5}$, Haoyu Shao$^{2,5}$\\[1pt]
  Xianhao Wang$^{2}$, Zimeng Yuan$^{2,6}$, Song-Chun Zhu$^{1,2,7}$, Baoxiong Jia$^{2,\dagger}$, Siyuan Huang$^{2,\dagger}$}

\AddToHook{shipout/foreground}{%
  \ifnum\value{page}=1\relax
    \put(0,-30){\makebox[\paperwidth][c]{%
      \parbox{\textwidth}{\centering\normalfont\fontsize{8}{9.5}\selectfont
      This work has been submitted to IEEE for possible publication. Copyright may be transferred\\
      without notice, after which this version may no longer be accessible.}}}%
  \fi}
\AddToHook{shipout/before}{%
  \ifnum\value{page}>1\relax
    \setbox\ShipoutBox=\vbox{\kern9bp\box\ShipoutBox}%
  \fi}

\newcommand{\SteerAffiliations}{%
\begingroup
\fontsize{9}{10.5}\selectfont
$^{1}$Peking University\qquad $^{2}$State Key Laboratory of General Artificial Intelligence, BIGAI\\
$^{3}$Shandong University\quad $^{4}$Beijing Institute of Technology\quad $^{5}$University of Science and Technology of China\\
$^{6}$Beihang University\qquad $^{7}$Tsinghua University\qquad $^{\dagger}$Corresponding authors\\[1.6pt]
\textbf{Project Page:}\enspace\href{https://steerwbc.github.io/}{\textcolor[HTML]{145B91}{\texttt{https://steerwbc.github.io/}}}\par
\endgroup
\vspace{4pt}%
}

\makeatletter
\IEEEaftertitletext{%
\vspace{-14pt}%
\noindent\begin{minipage}{\textwidth}
\centering
\SteerAffiliations
\includegraphics[width=0.93\linewidth]{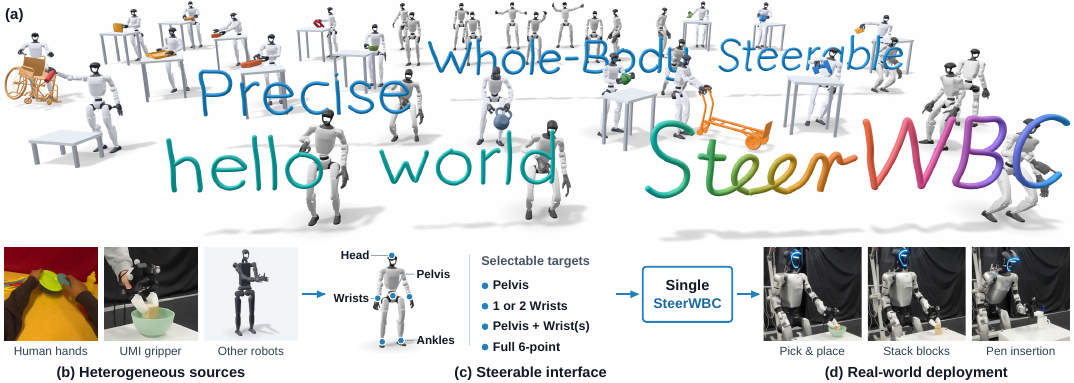}
\def\@captype{figure}
\caption{\textbf{One policy, diverse whole-body behaviors.} \textbf{(a)} A single \model{} policy air-writes, walks, and performs tabletop and ground loco-manipulation in physics simulation. \textbf{(b)} Sparse pose trajectories from human hands, hand-held grippers, and other robots map through \textbf{(c)} a steerable six-keypoint interface and a single \model{} policy to \textbf{(d)} real-world manipulation and visuomotor execution on a Unitree G1.}
\label{fig:overview}
\end{minipage}%
\vspace{0.15\baselineskip}%
}
\makeatother

\begin{document}
\maketitle
\thispagestyle{empty}
\pagestyle{empty}

\begin{abstract}
Humanoid manipulation data remains scarce, while demonstrations from human hands, hand-held grippers, and other robots are far more abundant.
Reusing these sources for humanoids requires a whole-body controller that executes sparse 6D keypoint trajectories with millimeter-level precision and coordinated body support.
Existing imitation-based whole-body trackers, often lacking global position feedback, drift by several centimeters, whereas decoupled controllers recover end-effector precision at the cost of whole-body coordination.
We present SteerWBC, a whole-body controller built to execute sparse keypoint trajectories steerably and precisely.
We train a single masked Transformer directly with RL on a curated, physics-verified loco-manipulation corpus to track any of eight subsets of six keypoints spanning the pelvis, head, wrists, and ankles.
Rather than imitating full-body reference motions, SteerWBC uses command-dependent supervision to focus precision on commanded keypoints while letting the supporting body coordinate and uncommanded arms balance, and feeds explicit heading-frame pose errors to suppress global drift.
Across 1,383 unseen loco-manipulation test motions (9.8~h), SteerWBC achieves 7.0--7.2~mm wrist error (nearly $3\times$ lower than Anchor~1 and $7\times$ lower than ScaleBFM) and holds millimeter-level error on gripper and humanoid trajectories.
Experiments in simulation and on a real Unitree G1 show that SteerWBC can directly replay demonstrations from other embodiments and serve as the execution layer for closed-loop visuomotor policies.

\end{abstract}


\section{Introduction}
\label{sec:introduction}

Collecting large-scale manipulation data for humanoid robots
remains challenging as teleoperation is labor-intensive
and is often difficult to generalize across embodiments.
A promising approach is to leverage demonstrations collected
with human hands~\citep{egodex,egomimic},
hand-held grippers~\citep{umi,hifi_umi},
or other robots~\citep{humanoid_everyday,simple}.
However, these demonstrations often lack joint-space
trajectories that a target humanoid can execute directly.
To bridge this gap, humanoid loco-manipulation tasks can be represented by the 6D pose trajectories of a sparse set of task-relevant keypoints, such as the wrists and pelvis~\citep{khatib1987operational,escande2014hqp,umionlegs}.
While this sparse representation facilitates the transfer of task intent across embodiments, it leaves the required whole-body motion largely unspecified.

Executing these sparse keypoint trajectories requires a whole-body controller that is both \emph{precise} and \emph{steerable}.
First, even a small positional offset can cause a grasp to fail, even when the robot reproduces the shape of the demonstrated wrist trajectory.
Second, the commanded keypoints vary across demonstrations.
A demonstration recorded with a hand-held gripper may specify only the wrist trajectory, leaving the controller to determine how the pelvis should move.
When the pelvis trajectory is also specified, the same controller must precisely track both.

\begin{table*}[t]
\centering
\caption{Command interfaces and demonstrated capabilities of humanoid whole-body controllers for manipulation.}
\label{tab:comparison}
\footnotesize
\setlength{\tabcolsep}{2.7pt}
\renewcommand{\arraystretch}{1.03}

\ifdefined\ding
  \ifdefined\textcolor
    \def\cmark{\textcolor[RGB]{6,113,78}{\ding{51}}}
    \def\xmark{\textcolor[RGB]{176,47,46}{\ding{55}}}
  \else
    \providecommand{\cmark}{\ding{51}}
    \providecommand{\xmark}{\ding{55}}
  \fi
\fi

\newcommand{\swhead}[1]{%
    \textbf{\shortstack{#1}}}
\newcommand{\swspan}[2]{%
    \raisebox{#1\normalbaselineskip}[0pt][0pt]{%
    \textbf{\shortstack{#2}}}}

\begin{tabular*}{\textwidth}{@{\extracolsep{\fill}}lcccccccc@{}}
\toprule
& \multicolumn{4}{c}{\textbf{Command interface}}
& & & & \\
\cmidrule(lr){2-5}

\swspan{1.10}{Method}
& \swhead{One\\wrist}
& \swhead{Both\\wrists}
& \swhead{Pelvis +\\one wrist}
& \swhead{Pelvis +\\both wrists}
& \swspan{0.66}{World-frame\\feedback}
& \swspan{0.66}{End-effector\\precision}
& \swspan{0.66}{Robot-free\\demos}
& \swspan{0.66}{Demo replay\\on hardware} \\

\midrule

HOMIE~\citep{homie}
& \xmark & \xmark & \xmark & \xmark
& \xmark & \xmark & \xmark & \xmark \\

TWIST2~\citep{twist2}
& \xmark & \xmark & \xmark & \xmark
& \xmark & \xmark & \xmark & \xmark \\

SONIC~\citep{sonic}
& \xmark & \xmark & \xmark & \xmark
& \xmark & \xmark & \xmark & \xmark \\

HOVER~\citep{hover}
& \xmark & \xmark & \xmark & \xmark
& \xmark & \xmark & \xmark & \xmark \\

ScaleBFM~\citep{scalebfm}
& \xmark & \cmark & \xmark & \cmark
& \cmark & \xmark & \xmark & \xmark \\

Anchor 1~\citep{anchor1}
& \xmark & \xmark & \xmark & \xmark
& \cmark & \xmark & \xmark & \xmark \\

HiWET~\citep{hiwet}
& \cmark & \cmark & \xmark & \xmark
& \cmark & \cmark & \xmark & \xmark \\

ResGAC~\citep{resgac}
& \xmark & \xmark & \xmark & \xmark
& \cmark & \cmark & \xmark & \xmark \\

Workhorse~\citep{workhorse}
& \xmark & \xmark & \xmark & \xmark
& \xmark & \xmark & \cmark & \xmark \\

Whole-Body UMI~\citep{wholebodyumi}
& \xmark & \cmark & \xmark & \xmark
& \xmark & \xmark & \cmark & \xmark \\

\midrule

\textbf{\model{} (ours)}
& \cmark & \cmark & \cmark & \cmark
& \cmark & \cmark & \cmark & \cmark \\

\bottomrule
\end{tabular*}
\end{table*}

Existing humanoid controllers struggle to achieve both precision and steerability within a single policy (Table~\ref{tab:comparison}).
Decoupled approaches~\citep{homie,amo} control the upper and lower body separately, limiting the coordination of leg and torso movements to support manipulation.
While whole-body motion trackers enable such coordination, their task-space accuracy remains limited by several factors.
First, retargeting cross-embodiment demonstrations to the target humanoid~\citep{humi,bifrostumi} can introduce end-effector pose errors.
Second, general-purpose motion trackers~\citep{humanplus,twist2,sonic,hover,scalebfm} typically cover a broad range of motions, from everyday activities to highly dynamic maneuvers, yet a unified training objective may struggle to accommodate their varying precision requirements.
Moreover, many trackers lack explicit global position feedback, further exacerbating spatial drift. Recent task-space controllers~\citep{anchor1,hiwet,resgac,workhorse} explicitly target manipulation precision but typically rely on fixed keypoint configurations or task-specific policies, limiting their steerability.

To address these challenges, we present \model{}, a precise and steerable whole-body controller for humanoid manipulation (Fig.~\ref{fig:overview}). The controller directly executes sparse keypoint trajectories under different command configurations, eliminating the need to retarget demonstrations into full-body reference motions at deployment.
Our key insight is that the same body part can serve different roles under different commands, and its training objective should change accordingly. Building on this insight, we introduce a command-dependent supervision strategy that enforces precise tracking of commanded keypoints, provides coarse motion guidance for supporting body parts, and frees uncommanded arms from reference tracking to facilitate balance.
To further improve task-space accuracy and suppress global drift, we combine coarse- and fine-scale tracking rewards with explicit pose error feedback expressed in the robot's heading frame. Finally, we train a single masked Target--State Transformer directly via reinforcement learning on a curated loco-manipulation corpus. The resulting policy supports eight command modes across six keypoints.

Overall, our contributions are fourfold:
\begin{itemize}[leftmargin=1.2em, itemsep=2pt, topsep=3pt]
    \item We present \model{}, a precise and steerable whole-body
    controller that directly executes sparse 6D keypoint trajectories.
    This unified interface enables cross-embodiment demonstration
    replay and closed-loop visuomotor control without requiring
    full-body reference motions at deployment.

    \item We introduce a command-dependent supervision strategy
    that adapts the training objective of each body part to its
    role in the current command. It enforces precise tracking of
    commanded keypoints, provides coarse motion guidance for
    supporting body parts, and frees uncommanded arms from
    reference tracking.

    \item We design a Target--State Transformer that uses masked
    attention to accommodate eight command modes across six
    keypoints within a single policy. To suppress global drift,
    we incorporate explicit pose error feedback expressed in
    the robot's heading frame.

    \item We validate \model{} through both simulation and
    real-world experiments. Across 1,383 unseen motions in
    simulation, \model{} maintains a mean wrist position error
    of approximately 7~mm whether tracking a single wrist or
    all six keypoints. On a real Unitree G1, the same controller
    enables direct replay of hand-held gripper demonstrations
    and closed-loop manipulation with
    GR00T N1.7~\citep{gr00tn1,gr00tn17}.
\end{itemize}
\section{Related Work}
\label{sec:related}

\paragraph{Cross-Embodiment Manipulation Data and Transfer}
Scaling humanoid manipulation relies on diverse demonstration sources beyond robot-specific teleoperation~\citep{homie,twist2}, including egocentric human hand datasets~\citep{egodex,egomimic}, robot-free hand-held grippers~\citep{umi,hifi_umi}, and cross-humanoid corpora~\citep{humanoid_everyday,simple}. Keypoint pose trajectories provide a natural cross-embodiment representation across these sources (Table~\ref{tab:comparison}), enabling end-effector policy transfer on quadrupeds~\citep{umionlegs}. For humanoids, however, prior transfer pipelines bridge cross-embodiment data through full-body retargeting or specialized trackers~\citep{humi,bifrostumi}, or rely on online motion generation and whole-body priors at deployment~\citep{wholebodyumi,sphlm}. In contrast, \model{} directly executes sparse keypoint trajectories across these heterogeneous sources, eliminating full-body retargeting and online motion generation.

\paragraph{Whole-Body Motion Trackers with Partial Targets}
Most partial-target humanoid controllers inherit a motion-imitation objective~\citep{humanplus}. MaskedMimic~\citep{maskedmimic}, HOVER~\citep{hover}, OmniH2O~\citep{omnih2o}, and MaskedManipulator~\citep{maskedmanipulator} distill full-body motion-tracking teachers into sparse-target or masked-goal students, and concurrent work METATRON~\citep{metatron} distills trackers into a promptable controller for expressive whole-body skills rather than precise manipulation, while SONIC~\citep{sonic} consumes full-body or 3-point VR references with specialized planners. ULTRA~\citep{ultra} and AnyBody~\citep{anybody} combine latent spaces with goal-conditioned or residual RL. Most closely related, ScaleBFM~\citep{scalebfm} trains a masked Transformer with RL but still rewards whole-body reference tracking. By contrast, rather than distilling a full-body teacher or rewarding whole-body reference tracking, \model{} trains directly with RL under command-dependent precision supervision and explicit heading-frame pose error feedback to focus accuracy on commanded keypoints.

\paragraph{Task-Space Precision and Whole-Body Coordination}
Classical operational-space~\citep{khatib1987operational} and hierarchical quadratic programming~\citep{escande2014hqp} coordinate tasks via redundancy resolution, and learned quadrupedal controllers achieve accurate end-effector tracking~\citep{umionlegs,wholebodyeeftracking}. On humanoids, decoupled arm-IK and upper-body pipelines~\citep{homie,amo} sacrifice coordinated leg and waist support. Meanwhile, specialized task-space trackers narrow the interface or deployment scope: HiWET~\citep{hiwet} coordinates base and waist height for geometric wrist paths without grasping or visuomotor control, ResGAC~\citep{resgac} pairs bilateral end-effector tracking with explicit base-velocity commands, CLOT~\citep{clot} and CLONE~\citep{clone} curb drift for teleoperation, Workhorse~\citep{workhorse} trains a separate five-link tracker per task, and concurrent Anchor~1~\citep{anchor1} adds explicit error feedback over a fixed five-point interface (pelvis, wrists, and ankles) without flexible wrist-only or single-wrist modes. In contrast, \model{} pairs heading-frame pose error feedback with whole-body support in a single steerable controller across flexible keypoint subsets (including wrist-only and single-wrist modes), achieving precise tracking for both cross-embodiment demonstration replay and closed-loop visuomotor policies.
\section{Method}
\label{sec:method}

\begin{figure}[t]
\centering
\includegraphics[width=0.86\linewidth]{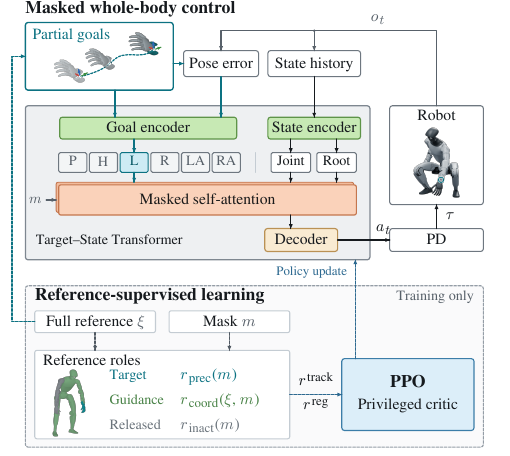}
\caption{\textbf{\model{} architecture and command-dependent training.} Active keypoint slots supply heading-frame target windows and current pose errors to a Target--State Transformer, where masked attention excludes inactive slots and an action head reads 29-DoF actions from the joint-state token. During training, a privileged critic observes the full reference while command-dependent rewards separate per-keypoint precision $r_{\mathrm{prec}}$, supporting-body guidance $r_{\mathrm{coord}}$, and uncommanded-arm regularization $r_{\mathrm{inact}}$.}
\label{fig:method_overview}
\end{figure}

We design \model{} for task execution, prioritizing accurate tracking on commanded keypoints while letting the rest of the body coordinate freely. During training, a mode mask assigns each body part of a reference clip one of three roles (Fig.~\ref{fig:method_overview}). We assign precise tracking rewards to \emph{Target} keypoints, apply coarse \emph{Guidance} supervision to the supporting body toward natural stepping, and leave \emph{Released} uncommanded arms free to balance. At deployment, one policy consumes only the commanded keypoint targets, heading-frame pose errors, and proprioceptive history.

\subsection{Steerable Keypoint Interface}
\label{sec:method_interface}

To serve demonstrations and high-level policies that specify different keypoint subsets, \model{} exposes six keypoints covering the pelvis (P), head-top (H), left and right wrists (L, R), and left and right ankles (LA, RA), gated by a 6-bit binary mode mask $m$ across eight command modes: pelvis-only, unilateral or bilateral wrists with or without the pelvis, and full six-keypoint control. Each commanded keypoint receives 50~Hz world-frame reference poses $(p_k^{\mathrm{ref}}, R_k^{\mathrm{ref}})$ spanning $-0.16$~s of history for velocity cues to $+0.64$~s of preview for anticipatory stepping. From the localized base pose and joint encoders, forward kinematics yields the current keypoint poses $(p_k, R_k)$. Observation $o_t$ bundles active target windows, heading-frame pose errors (Section~\ref{sec:method_policy_representation}), and proprioceptive history; policy $\pi_\theta(a_t \mid o_t, m)$ outputs 29-DoF joint-position offsets as 50~Hz PD targets, while grippers run on an independent channel.

Offline human-hand, hand-held gripper, and cross-humanoid trajectories map directly into active keypoint slots after frame alignment without spatial rescaling or time warping. When a closed-loop visuomotor policy predicts relative pose chunks, we anchor each chunk in world coordinates using the robot's localized keypoint pose and the calibrated gripper-to-wrist offset.

\subsection{Command-Dependent Precision Supervision}
\label{sec:method_supervision}

Whole-body imitation rewards dilute centimeter-scale wrist errors across the whole body and force uncommanded arms to follow arbitrary references. Simply narrowing the kernel width $\sigma$ for all keypoints collapses early training at larger initial offsets. We instead score each commanded keypoint independently with coarse-and-fine exponential kernels:
\begin{equation}
\begin{aligned}
r_{\mathrm{prec}} = \sum_{k \in \text{active}} \Bigl[
  &w_{\mathrm{c}} \exp\!\Bigl(-\frac{\|p_k^{\mathrm{ref}} - p_k\|_2}{\sigma_{\mathrm{c}}}\Bigr) \\
  &+ w_{\mathrm{f}} \exp\!\Bigl(-\frac{\|p_k^{\mathrm{ref}} - p_k\|_2}{\sigma_{\mathrm{f}}}\Bigr) \\
  &+ w_R \exp\!\Bigl(-\frac{d_R(R_k^{\mathrm{ref}}, R_k)}{\sigma_R}\Bigr)
\Bigr],
\end{aligned}
\label{eq:method_precision}
\end{equation}
where $d_R(R_k^{\mathrm{ref}}, R_k)$ is the geodesic orientation error, and weights $(w_{\mathrm{c}}, w_{\mathrm{f}}, w_R)$ and scales $(\sigma_{\mathrm{c}}, \sigma_{\mathrm{f}}, \sigma_R)$ are listed in Table~\ref{tab:method_rewards}. Wrists combine a coarse position term at $\sigma_{\mathrm{c}}=0.30$~m with a fine term at $\sigma_{\mathrm{f}}=0.04$~m, so that broad capture coexists with steep gradients over the 1--5~cm band. The pelvis and head-top use fine position terms ($\sigma=0.03$--$0.04$~m), while ankle and active pelvis targets additionally include coarse-or-orientation and velocity terms.

\begin{table}[t]
\centering
\caption{Training reward terms, scales $\sigma$, and weights.}
\label{tab:method_rewards}
\footnotesize
\renewcommand{\arraystretch}{0.95}
\setlength{\tabcolsep}{1.5pt}
\begin{tabular*}{\columnwidth}{@{\extracolsep{\fill}}llr@{}}
\toprule
Group / Term & Scale $\sigma$ or form & Weight \\
\midrule
\multicolumn{3}{@{}l}{\textit{Commanded-keypoint precision $r_{\mathrm{prec}}$}} \\
Pelvis pos / ori & $\sigma=0.03,\,0.10$ & $1.0,\; 0.25$ \\
Pelvis lin / ang vel & $\sigma=0.15,\,0.50$ & $0.10,\; 0.10$ \\
Wrist coarse / fine pos & $\sigma=0.30,\,0.04$ & $1.5,\; 1.5$ \\
Wrist ori & $\sigma=0.40$ & $1.5$ \\
Head-top fine pos & $\sigma=0.04$ & $1.0$ \\
Ankle pos/ori/vel & $\sigma=0.15,0.03,0.15,0.50$ & $0.5,1.0,0.5,0.25$ \\
\midrule
\multicolumn{3}{@{}l}{\textit{Supporting-body guidance $r_{\mathrm{coord}}$}} \\
Pelvis pos / ori / vel & $\sigma=0.30,\,0.40,\,1.0,\,2.5$ & $0.5$ each \\
Local body pos / ori & $\sigma=0.30,\,0.40$ & $1.0$ each \\
Body lin / ang vel & $\sigma=1.0,\,2.5$ & $0.5$ each \\
Joint pos / vel & $\sigma=0.25,\,2.5$ & $0.5$ each \\
\midrule
\multicolumn{3}{@{}l}{\textit{Uncommanded arms $r_{\mathrm{inact}}$}} \\
Anchor / joint speed & L2 penalty & $-0.5,\,-0.05$ \\
Accel / rel.\ wrist vel & L2 penalty & $-0.1,\,-0.1$ \\
\midrule
\multicolumn{3}{@{}l}{\textit{General reg.\ $r_{\mathrm{gen}}$}} \\
Action / speed / soft lim. & L2 / hinge & $-0.1,-10^{-4},-10$ \\
Self-col. / air / survival & indicator / air / const. & $-1.0,\,+4.0,\,+4.0$ \\
\bottomrule
\end{tabular*}
\end{table}

Supporting-body guidance $r_{\mathrm{coord}}$ combines coarse world pelvis tracking with pelvis-local pose and joint tracking over the torso, legs, and commanded arms, guiding natural stepping even when the pelvis is uncommanded. We exclude uncommanded arms from reference tracking and early termination so they act as balance counterweights, applying only $r_{\mathrm{inact}}$ alongside the general penalties $r_{\mathrm{gen}}$ (Table~\ref{tab:method_rewards}). All precision and guidance terms use $\exp(-e/\sigma)$ in SI units of m, rad, m/s, and rad/s, multiplied by $\Delta t=0.02$~s. To prevent steep tracking gradients from destabilizing the gait, we split the reward into $r^{\mathrm{track}} = \Delta t\,(r_{\mathrm{prec}} + r_{\mathrm{coord}})$ and $r^{\mathrm{reg}} = \Delta t\,(r_{\mathrm{inact}} + r_{\mathrm{gen}})$. A privileged critic observing the full reference motion predicts separate value heads for $r^{\mathrm{track}}$ and $r^{\mathrm{reg}}$, averaging their GAE advantages before batch normalization~\citep{mysore2022multicritic}.

\subsection{Policy Representation}
\label{sec:method_policy_representation}

World-frame targets vary with global pose, whereas pelvis-attached frames couple torso pitch, roll, and heave into manipulation goals. We express active target windows and current pose errors in a \emph{ground-projected heading frame}, hereafter the heading frame, defined by the horizontal pelvis position $p_0$ at $z=0$ and the pelvis yaw rotation $R_{\mathrm{yaw}}$:
\begin{equation}
\begin{aligned}
\text{Target:}\;\; &\bigl(R_{\mathrm{yaw}}^\top (p_k^{\mathrm{ref}} - p_0),\; R_{\mathrm{yaw}}^\top R_k^{\mathrm{ref}}\bigr), \\
\text{Pose error:}\;\; &\delta p_k = R_{\mathrm{yaw}}^\top (p_k^{\mathrm{ref}} - p_k), \\
&\delta R_k = R_{\mathrm{yaw}}^\top R_k^{\mathrm{ref}} R_k^\top R_{\mathrm{yaw}},
\end{aligned}
\label{eq:method_target_frame}
\end{equation}
encoding $R_{\mathrm{yaw}}^\top R_k^{\mathrm{ref}}$ in 6D~\citep{zhou2019continuity} and $\delta R_k$ as 3D axis-angle. Ground projection preserves height for crouching and overhead reaching without pitch or roll coupling, while the pose errors $(\delta p_k, \delta R_k)$ provide explicit localization feedback.

Concatenating masked vectors leaks zero-padding bias across modes. Our Target--State Transformer therefore encodes each of the six keypoint slots, including its pose errors, with a shared goal MLP, embeds $0.32$~s joint and root histories with two state MLPs, and adds token-identity embeddings (Fig.~\ref{fig:method_overview}). We zero inactive slots before and after observation normalization. A 3-layer pre-norm masked Transformer of width 128 with 4 heads and $\approx 1$~M parameters excludes inactive slots from keys and values while keeping state tokens visible, and an action head decodes 29-DoF offsets from the joint-state token.

\subsection{Training Data and Optimization}
\label{sec:method_data}

Because the target regime is slow-to-normal-speed manipulation, we train only on loco-manipulation and omnidirectional locomotion, excluding the dancing, acrobatic kicks, and fast running that general whole-body trackers typically pool with manipulation. We construct this 90.9~h, 50~Hz \emph{curated loco-manipulation corpus} in three stages (Fig.~\ref{fig:data_pipeline}):

\begin{figure}[t]
\centering
\includegraphics[width=0.87\linewidth]{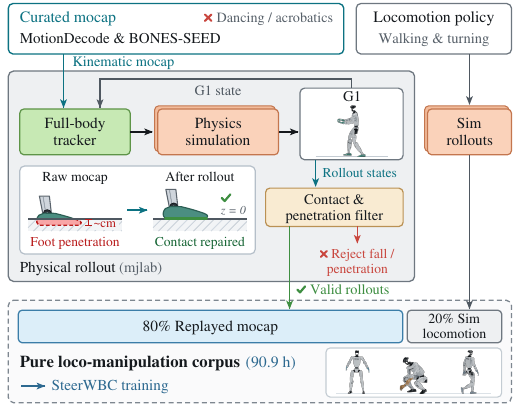}
\caption{\textbf{Physical rollout pipeline for the curated loco-manipulation corpus.}
We replay retargeted reference motions in mjlab to correct foot penetration and discard rollouts with falls or severe penetration. The resulting mocap and simulated locomotion are sampled at an $80{:}20$ ratio during training.}
\label{fig:data_pipeline}
\end{figure}
\begin{enumerate}[leftmargin=1.2em, itemsep=1pt, topsep=1.5pt]
\item \emph{Domain-focused curation:} From G1-retargeted MotionDecode~\citep{motiondecode} and BONES-SEED~\citep{bonesseed} mocap, we retain everyday locomotion and manipulation motions while excluding dancing, acrobatics, high-speed gaits, and kinematically invalid clips.
\item \emph{Physical rollout and filtering:} To address foot penetration and balance artifacts introduced by kinematic retargeting, we roll out each clip on G1 in mjlab using a full-body tracker, discard unstable or severely penetrating rollouts, and retain physically feasible states as references. This process eliminates foot penetration that averages approximately 2.5~cm in some retargeted clips. The resulting dataset comprises 76.8~h of training data and 9.8~h of test data across disjoint motion families.
\item \emph{Locomotion rollout mix:} To broaden omnidirectional stepping and turning coverage, we mix 80\% replayed mocap with 20\% simulated locomotion rollouts totaling 14.1~h, forming a 90.9~h corpus.
\end{enumerate}

We train one policy from scratch via parallel asymmetric actor-critic PPO~\citep{schulman2017ppo} in mjlab on MimicLite~\citep{mimiclite} at 200~Hz physics and 50~Hz control. At each episode reset, we sample uniformly across the eight command modes and randomize friction, link masses, PD gains, actuator delay, observation noise, root pushes, and $0$--$2$~kg per-hand payloads.

\section{Experiments}
\label{sec:experiments}

We conduct experiments in simulation and on a Unitree G1 to assess whether a single \model{} policy can track different subsets of keypoints with the precision required for manipulation. We organize our evaluation around five questions.
\begin{itemize}[leftmargin=2.1em, itemsep=1pt, topsep=2pt, parsep=0pt]
    \item[\textbf{Q1:}] How accurately does \model{} track keypoints across different command modes?
    \item[\textbf{Q2:}] How much does whole-body coordination extend the reachable workspace?
    \item[\textbf{Q3:}] Can \model{} directly execute demonstrations from other embodiments?
    \item[\textbf{Q4:}] How well does \model{} support closed-loop visuomotor policies in simulation and on hardware?
    \item[\textbf{Q5:}] Which design choices contribute most to tracking accuracy?
\end{itemize}

\vspace{3pt}\noindent\textbf{Evaluation Metrics.}
We report the mean position error (mm) and orientation error (deg) of commanded keypoints in the world frame.
We also report the tracking success rate (SR).
Tracking fails if any commanded keypoint exceeds the position tolerance of $0.4$~m or the orientation tolerance of $1.2$~rad for five consecutive frames.
For manipulation, we report the fraction of trials in which the robot completes the task.

\subsection{Precise Tracking and Whole-Body Workspace}
\label{sec:exp_accuracy}

\begin{table}[ht]
\centering
\caption{World-frame tracking on the held-out test set. Dashes indicate uncommanded keypoints or unreported pelvis orientation errors.}
\label{tab:exp_tracking}
\footnotesize
\renewcommand{\arraystretch}{0.92}
\setlength{\tabcolsep}{1.5pt}
\begin{tabular*}{\columnwidth}{@{\extracolsep{\fill}}lrrrrr@{}}
\toprule
& \multicolumn{2}{c}{Wrist error $\downarrow$} & \multicolumn{2}{c}{Pelvis error $\downarrow$} & SR $\uparrow$ \\
\cmidrule(lr){2-3} \cmidrule(lr){4-5}
Method / Mode & mm & deg & mm & deg & (\%) \\
\midrule
\multicolumn{6}{@{}l}{\textit{Matched sparse commands (both wrists)}} \\
ScaleBFM-M & 55.00 & 5.56 & \multicolumn{1}{c}{--} & \multicolumn{1}{c}{--} & 99.28 \\
ScaleBFM-XL & 49.89 & 4.76 & \multicolumn{1}{c}{--} & \multicolumn{1}{c}{--} & 99.42 \\
\textbf{SteerWBC} & \textbf{7.22} & \textbf{0.91} & \multicolumn{1}{c}{--} & \multicolumn{1}{c}{--} & \textbf{99.93} \\
\midrule
\multicolumn{6}{@{}l}{\textit{Matched sparse commands (pelvis + both wrists)}} \\
ScaleBFM-M & 49.42 & 5.65 & 39.53 & 3.32 & 100.00 \\
ScaleBFM-XL & 47.53 & 4.60 & 34.84 & 3.49 & 100.00 \\
\textbf{SteerWBC} & \textbf{7.11} & \textbf{0.91} & \textbf{6.46} & \textbf{0.75} & 100.00 \\
\midrule
\multicolumn{6}{@{}l}{\textit{Native interfaces with full references or all targets}} \\
TWIST2 & 114.74 & 27.35 & 81.95 & \multicolumn{1}{c}{--} & 35.86 \\
SONIC & 78.70 & 9.54 & 71.38 & \multicolumn{1}{c}{--} & 87.85 \\
SONIC v1.1 & 84.61 & 6.58 & 79.01 & \multicolumn{1}{c}{--} & 82.43 \\
ScaleBFM-M (full mask) & 42.19 & 8.31 & 34.83 & \multicolumn{1}{c}{--} & 99.93 \\
ScaleBFM-XL (full mask) & 53.68 & 6.22 & 28.84 & \multicolumn{1}{c}{--} & 99.57 \\
Anchor 1 (5-pt, relocate) & 60.75 & 3.10 & 56.30 & 1.59 & 92.12 \\
Anchor 1 (5-pt, global) & 20.01 & 3.14 & 15.32 & 1.61 & 100.00 \\
\textbf{SteerWBC (six-point)} & \textbf{7.02} & \textbf{0.94} & \textbf{7.17} & \textbf{0.67} & \textbf{100.00} \\
\midrule
\multicolumn{6}{@{}l}{\textit{Remaining command modes (SteerWBC)}} \\
Pelvis only & \multicolumn{1}{c}{--} & \multicolumn{1}{c}{--} & 5.55 & 0.70 & 100.00 \\
Left or right wrist & 7.02 & 0.87 & \multicolumn{1}{c}{--} & \multicolumn{1}{c}{--} & 99.60 \\
Pelvis + single wrist & 7.00 & 0.88 & 6.01 & 0.72 & 99.96 \\
\bottomrule
\end{tabular*}
\end{table}

\paragraph{Tracking accuracy across command modes (Q1)}
We evaluate \model{} in MuJoCo on 1,383 held-out motions ($\approx 9.8$~h) from motion families unseen during training.
We use the official checkpoints of TWIST2~\citep{twist2}, SONIC~\citep{sonic}, ScaleBFM~\citep{scalebfm}, and Anchor~1~\citep{anchor1}.
For a direct comparison, we give \model{} and ScaleBFM identical trajectories for both wrists, with or without the pelvis.
We also test each controller through its native interface, including the \texttt{global} and \texttt{relocate} modes of Anchor~1.

Across all eight command modes, \model{} keeps mean position errors below 1~cm for the commanded wrists and pelvis (Table~\ref{tab:exp_tracking}).
Mean wrist position error stays near 7~mm whether the policy tracks a single wrist or all six keypoints.
Under both matched command configurations, \model{} reduces mean wrist position error by approximately 85\% relative to ScaleBFM-XL.
This gap persists even when both controllers achieve 100\% tracking success with the pelvis and both wrists commanded.
Among baselines using their native interfaces, Anchor~1 in \texttt{global} mode achieves the lowest wrist position error, still nearly three times that of \model{} in six-point mode.

\begin{figure}[t]
\centering
\includegraphics[width=0.72\linewidth]{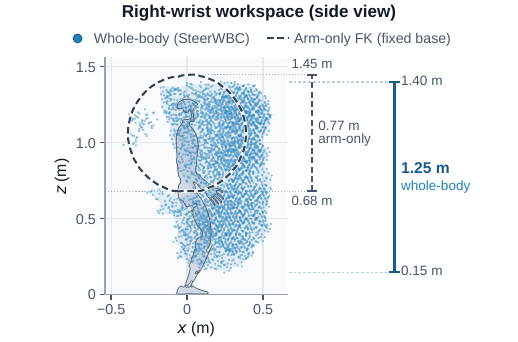}
\caption{\textbf{Emergent whole-body reachability under wrist-only commands.} Side view of reachable right-wrist targets from nominal standing with feet planted (blue) compared with the fixed-base 7-DoF arm-only envelope (dashed), expanding vertical reach by 63\%.}
\label{fig:workspace}
\end{figure}

\paragraph{Whole-body workspace coverage (Q2)}
Whole-body support extends the reachable workspace well beyond the arm alone. Commanding only the right wrist with feet planted, we probe dense targets from standing under sustained 20~mm / $5^\circ$ hold tolerances (Fig.~\ref{fig:workspace}). \model{} coordinates legs, pelvis, and torso to expand vertical reach by 63\% over the fixed-base 7-DoF arm envelope, extending the vertical span from 0.77~m to 1.25~m across heights of 0.15--1.40~m. Because only the right wrist is commanded, the robot is free to squat, lean forward, and reach overhead while the uncommanded left arm balances.

\subsection{Demonstration Reuse Across Sources (Q3)}
\label{sec:exp_reuse}

\begin{figure*}[t]
\centering
\includegraphics[width=0.82\textwidth]{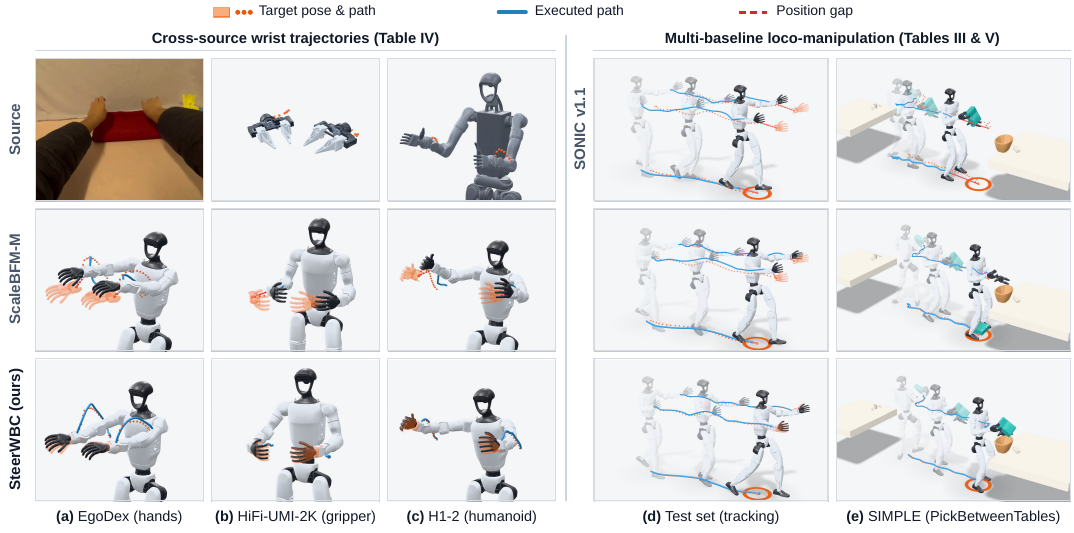}
\caption{\textbf{Wrist tracking and task replay across demonstration sources.}
\textbf{(a)--(c)}~ScaleBFM-M and \model{} track wrist trajectories from EgoDex human hands, HiFi-UMI-2K grippers, and a Unitree H1-2 using only wrist commands (Table~\ref{tab:exp_sources}). Translucent orange hands indicate target poses.
\textbf{(d)--(e)}~Three-frame overlays compare SONIC v1.1, ScaleBFM-M, and \model{} on a held-out walking sequence (Table~\ref{tab:exp_tracking}) and the SIMPLE \emph{PickBetweenTables} task (Table~\ref{tab:exp_simple}). In these examples, \model{} reaches the floor marker and carries the object over the basket.}
\label{fig:cross_source}
\end{figure*}

\paragraph{Execution of extracted wrist trajectories}
We use the full EgoDex test split~\citep{egodex} and 300 demonstrations each from HiFi-UMI-2K~\citep{hifi_umi} and Humanoid Everyday H1-2~\citep{humanoid_everyday}.
We align each trajectory to the G1's standing pose and use the extracted wrist poses directly as commands, without spatial rescaling or time warping.
We monitor falls and joint-limit violations throughout each rollout.
We compare \model{} and ScaleBFM-M because both can track wrist trajectories without pelvis or ankle references.

\model{} achieves a wrist tracking success rate of at least 99.94\% on each of the three datasets (Table~\ref{tab:exp_sources} and Fig.~\ref{fig:cross_source}(a)--(c)).
On HiFi-UMI-2K and H1-2, mean wrist position error stays below 10~mm in both single- and dual-wrist modes.
In dual-wrist mode, the corresponding errors for ScaleBFM-M exceed 65~mm on both datasets.
On EgoDex, \model{} more than halves the mean position error for each wrist relative to ScaleBFM-M.
Most residual errors occur when the demonstrated hand positions lie beyond the G1's reach.

\begin{table}[t]
\centering
\caption{Wrist tracking across demonstration sources. Anchor~1 and SONIC v1.1 lack native wrist-only interfaces.}
\label{tab:exp_sources}
\footnotesize
\renewcommand{\arraystretch}{0.93}
\setlength{\tabcolsep}{1.6pt}
\begin{tabular*}{\columnwidth}{@{\extracolsep{\fill}}llccccc@{}}
\toprule
& & \multicolumn{2}{c}{Pos.\ (mm) $\downarrow$} & \multicolumn{2}{c}{Ori.\ (deg) $\downarrow$} & SR $\uparrow$ \\
\cmidrule(lr){3-4} \cmidrule(lr){5-6}
Source & Controller & Left & Right & Left & Right & (\%) \\
\midrule
\multicolumn{7}{@{}l}{\textit{Dual-wrist mode}} \\
\multirow{2}{*}{EgoDex} & ScaleBFM-M & 59.01 & 65.28 & \textbf{7.05} & 8.04 & 97.16 \\
 & SteerWBC & \textbf{25.60} & \textbf{14.92} & 7.33 & \textbf{5.75} & \textbf{99.94} \\
\addlinespace[1.5pt]
\multirow{2}{*}{HiFi-UMI} & ScaleBFM-M & 82.19 & 82.53 & 6.96 & 7.25 & 99.33 \\
 & SteerWBC & \textbf{5.79} & \textbf{5.66} & \textbf{2.25} & \textbf{2.45} & \textbf{100.00} \\
\addlinespace[1.5pt]
\multirow{2}{*}{H1-2} & ScaleBFM-M & 65.67 & 80.57 & 7.94 & 8.87 & 97.67 \\
 & SteerWBC & \textbf{3.87} & \textbf{9.39} & \textbf{1.74} & \textbf{3.64} & \textbf{100.00} \\
\midrule
\multicolumn{7}{@{}l}{\textit{Single-wrist mode (unsupported by ScaleBFM-M)}} \\
HiFi-UMI & SteerWBC & 4.42 & 6.53 & 1.57 & 2.08 & 100.00 \\
H1-2 & SteerWBC & 2.54 & 6.36 & 1.06 & 2.52 & 100.00 \\
\bottomrule
\end{tabular*}
\end{table}

\begin{figure*}[t]
\centering
\includegraphics[width=0.80\textwidth]{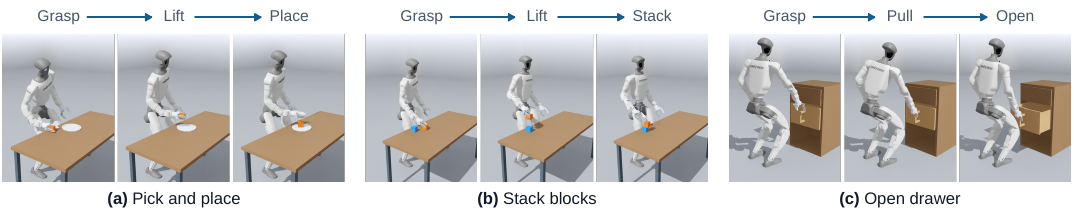}
\caption{\textbf{Closed-loop manipulation in Isaac Sim.}
\model{} executes commands from GR00T N1.7. Each sequence shows three stages of a rollout for \textbf{(a)}~pick and place, \textbf{(b)}~block stacking, and \textbf{(c)}~drawer opening (Table~\ref{tab:exp_sim_policy}).}
\label{fig:isaac_vla}
\end{figure*}

\begin{table}[t]
\centering
\caption{Task replay success rates (\%) and wrist errors on 358 SIMPLE demonstrations.}
\label{tab:exp_simple}
\footnotesize
\setlength{\tabcolsep}{1.2pt}
\begin{tabular*}{\columnwidth}{@{\extracolsep{\fill}}lrrrr@{}}
\toprule
Task & SONIC v1.1 & ScaleBFM-M & Anchor 1 & SteerWBC \\
\midrule
XMovePick & 0.0 & 11.0 & 88.1 & \textbf{99.1} \\
Handover & 38.4 & 36.4 & 75.8 & \textbf{87.9} \\
PickBetweenTables & 0.0 & 73.0 & \textbf{93.0} & 87.0 \\
CarryBox & 46.0 & \textbf{76.0} & 14.0 & 72.0 \\
\midrule
Overall success (\%) $\uparrow$ & 17.0 & 44.4 & 75.7 & \textbf{88.8} \\
\midrule
Wrist pos.\ error (mm) $\downarrow$ & 244.67 & 60.24 & 30.65 & \textbf{10.16} \\
Wrist ori.\ error (deg) $\downarrow$ & 4.08 & 5.26 & \textbf{2.80} & 3.71 \\
\bottomrule
\end{tabular*}
\end{table}

\paragraph{Task replay after controller replacement}
In MuJoCo, we replay 358 demonstrations spanning four manipulation tasks from SIMPLE~\citep{simple}.
We derive the reference trajectories from the recorded states and replay the original finger commands.
\model{} and ScaleBFM-M track the pelvis and both wrists.
Anchor~1 receives its native five-point global reference, including both ankles, and SONIC v1.1 tracks full-body joint trajectories.

\model{} achieves the highest overall replay success rate of 88.8\% (Table~\ref{tab:exp_simple}).
Given identical pelvis and wrist commands, \model{} tracks the wrists more accurately and achieves twice the replay success rate of ScaleBFM-M.
While the strongest baseline varies across tasks, \model{} ranks first or second on all four.
These results suggest that precise tracking of sparse keypoint trajectories enables the reuse of manipulation demonstrations across whole-body controllers without requiring full-body motion imitation.

\subsection{Closed-Loop Visuomotor Control in Simulation (Q4)}
\label{sec:exp_policy}

\begin{table}[t]
\centering
\caption{Closed-loop task success rates (\%) with GR00T N1.7 in Isaac Sim (50 trials per task and controller).}
\label{tab:exp_sim_policy}
\footnotesize
\setlength{\tabcolsep}{2pt}
\begin{tabular*}{\columnwidth}{@{\extracolsep{\fill}}lcccc@{}}
\toprule
Controller & Pick \& place & Stack blocks & Open drawer & Avg. \\
\midrule
SONIC v1.1 & 0 & 0 & 0 & 0.0 \\
ScaleBFM-M & 18 & 2 & 88 & 36.0 \\
Anchor 1 & 76 & 42 & 50 & 56.0 \\
SteerWBC & \textbf{84} & \textbf{78} & \textbf{98} & \textbf{86.7} \\
\bottomrule
\end{tabular*}
\end{table}

\begin{figure*}[t]
\centering
\includegraphics[width=\textwidth]{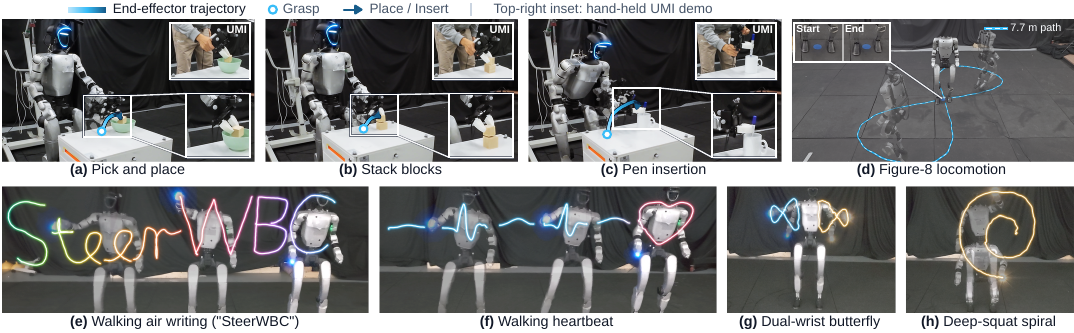}
\caption{\textbf{Real-world evaluation on a Unitree G1.}
\textbf{(a)--(c)}~Closed-loop GR00T N1.7 execution of three tasks learned from hand-held UMI demonstrations (top-right insets). Blue curves show end-effector trajectories (Table~\ref{tab:exp_real_policy}).
\textbf{(d)}~The robot follows a 7.7~m figure-eight path back to the blue floor marker.
\textbf{(e)--(h)}~The same controller traces light patterns while walking, moving both wrists, and squatting.}
\label{fig:real}
\end{figure*}

In Isaac Sim, we use SONIC~\citep{sonic} to teleoperate a Unitree G1 equipped with Dex1-1 grippers.
For each of the three tasks, we collect 100 demonstrations and fine-tune one GR00T N1.7 policy~\citep{gr00tn1,gr00tn17}.
Given RGB images from the head camera and proprioceptive observations, the policy directly predicts sequences of pose deltas for the pelvis and both wrists, along with gripper commands.

For each task, we evaluate all four controllers using the same GR00T checkpoint and the same 50 initial conditions.
\model{} and ScaleBFM-M track the resulting pelvis and wrist trajectories.
Since stepping is disallowed, we fix Anchor~1's two additional ankle targets at their initial standing poses.
SONIC v1.1 uses its \texttt{VR\_3PT} mode.

\model{} achieves the highest success rate on all three tasks (Fig.~\ref{fig:isaac_vla} and Table~\ref{tab:exp_sim_policy}).
Its average success rate of 86.7\% exceeds that of Anchor~1, the strongest baseline, by 30.7 percentage points.
Thus, even with a fixed visuomotor policy, the choice of whole-body controller substantially affects task success.

\subsection{Real-World Deployment on Unitree G1 (Q4)}
\label{sec:exp_real}

We equip the G1's left wrist with a UMI gripper and
camera (Fig.~\ref{fig:real}) and collect 100 robot-free
demonstrations per task using a hand-held UMI gripper.
Motion capture localizes the gripper during collection
and the robot base during execution in a shared world frame.

For open-loop replay, we map recorded gripper poses to wrist targets using the calibrated gripper-to-wrist transform.
In closed loop, a task-specific GR00T N1.7 policy predicts 0.80~s chunks of relative poses at 20~Hz from wrist RGB images and proprioception.
We resample the trajectories to 50~Hz for \model{}.

\model{} succeeds in 53 of 60 open-loop replay trials, including 17 of 20 pen insertions, and in 41 of 60 closed-loop trials with randomized object placements (Table~\ref{tab:exp_real_policy}).
Across replay tasks, mean wrist position errors measured by motion capture range from 11.1 to 15.9~mm and orientation errors from $2.9^\circ$ to $3.6^\circ$.
The same controller thus supports both direct demonstration replay and closed-loop execution of policies trained on those demonstrations.

\begin{table}[t]
\centering
\caption{Stage-wise and full-task success on the G1.}
\label{tab:exp_real_policy}
\footnotesize
\renewcommand{\arraystretch}{0.96}
\setlength{\tabcolsep}{2pt}
\begin{tabular*}{\columnwidth}
{@{\extracolsep{\fill}}lccl@{\hspace{3pt}}rc@{}}
\toprule
\multirow{2}{*}{Task} & Open-loop replay
& \multicolumn{4}{c}{GR00T N1.7 (closed loop)} \\
\cmidrule(lr){2-2}\cmidrule(lr){3-6}
& Full SR & Pick & \multicolumn{2}{c}{Second stage} & Full SR \\
\midrule
Pick and place & 90\% & 19/20 & Place  & 16/19 & \textbf{80\%} \\
Stack blocks   & 90\% & 18/20 & Stack  & 13/18 & \textbf{65\%} \\
Pen insertion  & 85\% & 16/20 & Insert & 12/16 & \textbf{60\%} \\
\midrule
\textbf{Overall} & \textbf{88.3\%} & 53/60
& \multicolumn{2}{c}{41/53} & \textbf{68.3\%} \\
\bottomrule
\end{tabular*}
\end{table}

\subsection{Ablation Study (Q5)}
\label{sec:exp_ablation}

We evaluate all variants across eight command modes under identical training budgets (Table~\ref{tab:exp_ablation}).
Removing heading-frame pose errors increases wrist position error the most (61\%), while omitting fine-scale rewards doubles pelvis position error.
Tracking uncommanded arms also increases both position errors.

\begin{table}[!htb]
\centering
\caption{Ablation results averaged over command modes. The masked MLP matches the Transformer's parameter count.}
\label{tab:exp_ablation}
\footnotesize
\renewcommand{\arraystretch}{0.92}
\setlength{\tabcolsep}{2.4pt}
\begin{tabular*}{\columnwidth}{@{\extracolsep{\fill}}lrrrrr@{}}
\toprule
& \multicolumn{2}{c}{Wrist error $\downarrow$} & \multicolumn{2}{c}{Pelvis error $\downarrow$} & SR $\uparrow$ \\
\cmidrule(lr){2-3} \cmidrule(lr){4-5}
Variant & mm & deg & mm & deg & (\%) \\
\midrule
\textbf{SteerWBC (full)} & \textbf{7.06} & 0.90 & \textbf{6.24} & 0.71 & 99.88 \\
\midrule
\multicolumn{6}{@{}l}{\textit{Supervision objective}} \\
Coarse-only position rewards & 9.80 & \textbf{0.83} & 12.49 & \textbf{0.66} & 99.86 \\
Tracking uncommanded arms & 8.08 & 1.24 & 10.55 & 1.41 & 99.78 \\
\midrule
\multicolumn{6}{@{}l}{\textit{Policy representation}} \\
w/o heading-frame pose errors & 11.36 & 1.49 & 6.99 & 0.83 & \textbf{99.92} \\
Masked MLP actor & 7.69 & 0.90 & 7.63 & 0.76 & 99.83 \\
\bottomrule
\end{tabular*}
\end{table}

\section{Conclusion}
\label{sec:conclusion}

We presented \model{}, a precise and steerable whole-body controller for humanoid loco-manipulation. By pairing command-dependent precision supervision with explicit heading-frame pose error feedback in a masked Target--State Transformer trained directly with RL on a curated, physics-verified loco-manipulation corpus, \model{} learns to accurately track commanded keypoints while autonomously coordinating the rest of the body. Our experiments demonstrate that a single policy maintains millimeter-level tracking accuracy across diverse command modes. We further show that the same keypoint interface enables direct leverage of cross-embodiment demonstrations and closed-loop visuomotor control both in simulation and on a real humanoid robot. These results highlight the potential of \model{} to serve as a foundational execution policy for general-purpose humanoid manipulation, unlocking cross-embodiment data at scale under a single precise and steerable controller.

\bibliographystyle{IEEEtran}
\bibliography{references}

\end{document}